\pdfoutput=1

\documentclass[10pt,twocolumn,letterpaper]{article}
\PassOptionsToPackage{table}{xcolor}%

\usepackage[T1]{fontenc}

\usepackage[pagenumbers]{cvpr}%
\usepackage{booktabs}
\usepackage{subcaption}
\usepackage{amssymb}
\usepackage[table]{xcolor}

\renewcommand{\paragraph}[1]{\vspace{.5em}\noindent\textbf{#1.}}

\usepackage{tabularx}
\usepackage{multirow}
\newcolumntype{Y}{>{\raggedright\arraybackslash}X}
\graphicspath{{figures/}{../figures/}}
\AtEndPreamble{\crefname{figure}{Fig.}{Figs.}\Crefname{figure}{Fig.}{Figs.}}

\definecolor{cvprblue}{rgb}{0.21,0.49,0.74}
\usepackage[pagebackref,breaklinks,colorlinks,allcolors=cvprblue]{hyperref}

\title{NAVSIMv2+: When Does LiDAR Help End-to-End Driving?}

\author{Youngwan Jin$^{1}$ \quad Junyong Lee$^{2}$ \quad Daehan Kim$^{1}$ \quad Seokhyeon Yoon$^{1}$ \quad Yagiz Nalcakan$^{2}$\\[0.5em]
$^{1}$Hyundai Rotem, Korea \qquad $^{2}$Yonsei University, Korea
}%

\begin{document}
\twocolumn[{%
\renewcommand\twocolumn[1][]{#1}%
\maketitle
\begin{center}
  \centering
  \captionsetup{type=figure}
  \includegraphics[width=\textwidth]{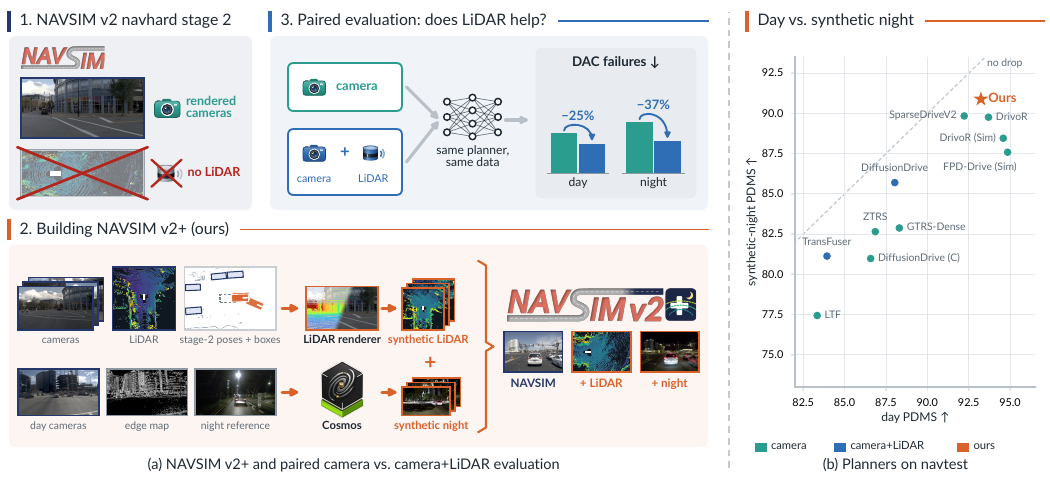}
  \captionof{figure}{\textbf{NAVSIM~v2+.} (a)~\textbf{1}:~the stage-2 scenes of NAVSIM~v2 (navhard) have rendered cameras but no LiDAR.
  \textbf{2}:~we add synthetic LiDAR to these scenes, together with synthetic-night scenes, and call the result NAVSIM~v2+.
  \textbf{3}:~paired evaluation of the same planner with and without LiDAR: scenes failing drivable-area compliance (DAC) by day and under synthetic night.
  (b)~Day and synthetic-night PDMS of our planner FuseDrive (Ours) and the other evaluated planners on navtest.}
  \label{fig:teaser}
\end{center}%
}]
\begin{abstract}

NAVSIM and NAVSIM~v2 have made end-to-end (E2E) planning research comparable and reproducible at scale, and they continue to accelerate it. E2E planners on these benchmarks are mostly camera-only, yet many works exploit the advantages of LiDAR to improve performance. Two conditions are still outside the scope of these benchmarks: navhard, the hardest protocol of NAVSIM~v2, renders only cameras, and navtest contains only daytime driving, so the value of LiDAR has never been measured where it should matter. Building on them, we introduce NAVSIM~v2+, which provides validated synthetic LiDAR for navhard and synthetic-night versions of navtest and navhard, a condition that is hard for cameras. With paired camera-only and camera+LiDAR planners, we show that adding LiDAR improves performance when the architecture uses it. The gain comes from more precise far-range road boundaries, which reduce drivable-area failures. Under synthetic night on navtest, the camera-only planner of each pair degrades more than its camera+LiDAR counterpart. Based on these findings, we present FuseDrive, a state-of-the-art fusion-based planner. FuseDrive achieves the best navtest scores averaged over day and synthetic night and is comparable to the best methods by day. Project page: \url{https://thatnn-jin.github.io/navsimv2plus/}.
\end{abstract}

\section{Introduction}
\label{sec:intro}

End-to-end (E2E) autonomous driving has attracted broad attention, and much of its recent progress is owed to NAVSIM~\cite{dauner2024navsim} and NAVSIM~v2~\cite{cao2025pseudosim}: they give the community a common protocol, simulation-based metrics and, with pseudo-simulation, a test of hard driving states, and most recent planners are developed and compared on them.
Most current planners use cameras only~\cite{chen2026fpddrive,kirby2026drivor,li2025ztrs}. LiDAR provides accurate metric range measurements and is largely invariant to ambient illumination~\cite{lee2024lidar}, and many works use it to improve planning performance~\cite{chitta2022transfuser,liao2025diffusiondrive,li2024hydramdp}.
Two conditions in which LiDAR should matter most are not yet covered by these benchmarks.
The first is hard driving states: navhard, the hardest protocol of NAVSIM~v2~\cite{cao2025pseudosim}, renders only cameras in its synthetic second stage, so prior work removes the LiDAR input of its planners when evaluating on it~\cite{tian2026simscale,cheng2026mojito}.
The second is low light: navtest and navhard contain only daytime driving.
Camera-only and camera+LiDAR planners have therefore been compared only across different methods or on daytime navtest~\cite{wozniak2026prix,cheng2026mojito}, and the question of whether LiDAR helps E2E planning remains open.

To this end, we introduce \textbf{NAVSIM~v2+}, which builds on NAVSIM~v2, keeps its scenes, annotations, metrics and protocol, and adds the two missing conditions (\cref{fig:teaser}).
First, it provides synthetic LiDAR for navhard.
We reconstruct every navhard segment from its recorded cameras and LiDAR and render LiDAR sweeps at the stage-2 poses in the format of the recorded sensor, so that camera+LiDAR planners run the official two-stage protocol without modification.
Second, it provides synthetic-night versions of navtest and navhard, in which a pre-trained generative model converts the daytime camera images to night while the annotations stay unchanged.
Both additions are validated before they are used for evaluation (\cref{sec:benchmark}).

To identify the effect of LiDAR, we evaluate pairs of planners that differ only in the LiDAR input and are trained on real daytime data. We evaluate them on navtest and navhard, by day and under synthetic night. With LiDAR, the same planner fails drivable-area compliance in fewer scenes, by day and at night (\cref{fig:teaser}a). We further analyze on which roads and at which step of the planner the gain arises.
Motivated by this observation, we propose FuseDrive, a camera+LiDAR planner that trains its candidate-selection module directly on the planning metric. Averaged over day and synthetic night on navtest, FuseDrive achieves the highest PDMS and EPDMS among all evaluated planners, and it ranks first under synthetic night (\cref{fig:teaser}b).

Our contributions:
\begin{enumerate}
\item \textbf{NAVSIM~v2+}: synthetic LiDAR for navhard stage 2, validated against real LiDAR, and synthetic-night versions of navtest and navhard, validated on navtest.
\item \textbf{LiDAR benefit}: with planner pairs that differ only in the LiDAR input, LiDAR improves daytime planning for the architecture that uses it, and under synthetic night on navtest the camera-only planner of each pair degrades more than its camera+LiDAR counterpart. More precise far-range road boundaries reduce drivable-area failures.
\item \textbf{Our method}: we propose FuseDrive, a camera+LiDAR planner with the highest navtest score averaged over day and synthetic night among the evaluated planners.
\end{enumerate}

\section{Related work}
\label{sec:related_work}

How end-to-end planners are evaluated determines which sensors can be compared. On nuScenes~\cite{caesar2020nuscenes}, open-loop models that receive ego status rely predominantly on it and underuse perception~\cite{li2024egostatus}. nuPlan~\cite{caesar2021nuplan} introduced a closed-loop planning benchmark, where a simple planner outperformed an extensive set of competitors~\cite{dauner2023parting}. NAVSIM scores trajectories with a non-reactive simulator over a short horizon, which aligns better with closed-loop results than displacement errors~\cite{dauner2024navsim}. NAVSIM~v2 adds pseudo-simulation, in which synthetic observations of nearby states, rendered with a Gaussian-splatting pipeline based on MTGS, supplement the real frames~\cite{cao2025pseudosim,li2025mtgs}. These observations are camera images, so prior work removes the LiDAR input of its planners when evaluating on navhard~\cite{tian2026simscale,cheng2026mojito}. We keep the NAVSIM~v2 protocol and extend its sensors with LiDAR for navhard stage 2 and synthetic-night versions of navtest and navhard.

Planners also differ in whether they use LiDAR at all. Camera-only planners range from unified perception-to-planning stacks~\cite{hu2023uniad} and vectorized or sparse scene representations~\cite{jiang2023vad,sun2024sparsedrive} to proposal-centric~\cite{guo2025ipad} and register-token~\cite{kirby2026drivor} designs, with added supervision~\cite{chen2026fpddrive} or simulated data~\cite{tian2026simscale}. Fusion planners combine images with LiDAR: TransFuser fuses both by self-attention~\cite{chitta2022transfuser}, Hydra-MDP builds on it~\cite{li2024hydramdp}, and DiffusionDrive takes front cameras and LiDAR on NAVSIM~\cite{liao2025diffusiondrive}. In perception, both modalities are commonly fused in a shared BEV space~\cite{liu2023bevfusion,liang2022bevfusion,yang2025daocc}. Modality comparisons for planning so far are either across methods or within a single architecture. PRIX is camera-only, compares its NAVSIM scores with multimodal planners as reported, and notes that LiDAR remains important for robustness~\cite{wozniak2026prix}. MOJITO ablates its input modalities within one architecture on NAVSIM~v1 navtest, where an image-only variant outperforms two LiDAR variants but not the full model, and it drops LiDAR on navhard stage 2~\cite{cheng2026mojito}. For two architectures, we compare camera-only and camera+LiDAR planners that share a recipe and differ only in the LiDAR input, on navhard and under synthetic night.

Many NAVSIM planners generate candidate trajectories and select one with a learned scorer. VADv2 scores a discrete planning vocabulary~\cite{jiang2026vadv2}. Hydra-MDP trains heads to predict the simulator sub-scores of each vocabulary trajectory, and Hydra-MDP++ adds rule-based teachers~\cite{li2024hydramdp,li2025hydramdppp}. GTRS, DriveSuprim, and SparseDriveV2 scale and refine this scoring~\cite{li2025gtrs,yao2026drivesuprim,sun2026sparsedrivev2}, ZTRS trains a scorer with rule-based rewards and no human demonstrations~\cite{li2025ztrs}, and WoTE scores candidates with a BEV world model~\cite{li2025wote}. DrivoR learns PDM sub-scores against an oracle scorer~\cite{kirby2026drivor}. DriveZero distills a reinforcement-learning teacher that re-ranks sampled actions with its critic~\cite{he2026drivezero}, and TOAD searches against the scorer at test time~\cite{xu2026toad}. FuseDrive does not introduce a new scorer: training scorers against simulator sub-scores is established~\cite{li2024hydramdp,kirby2026drivor}. We add an analysis showing that, for the DiffusionDrive pair, LiDAR reduces drivable-area failures through a more precise far road boundary, which FuseDrive builds on.

Constructing such a benchmark relies on recent advances in sensor simulation and data editing. Early approaches such as LiDARsim refine ray-cast LiDAR scans using a learned network~\cite{manivasagam2020lidarsim}. More recently, neural simulators have enabled joint rendering of camera and LiDAR modalities~\cite{yang2023unisim,tonderski2024neurad}, while Gaussian-splatting methods achieve this in real time~\cite{splatad,turki2026simuli}. Other works focus exclusively on LiDAR synthesis through panoramic Gaussian splatting~\cite{jiang2025gslidar}, diffusion priors~\cite{chen2026lidargspp}, or view extrapolation~\cite{huang2026lidarevs}. In parallel, generative models have been developed to edit camera imagery, including ChatSim via language commands~\cite{wei2024chatsim}, Panacea through controllable weather and time-of-day panoramic video generation~\cite{wen2024panacea}, and Cosmos-Transfer2.5 via simulation-to-real and real-to-real translation~\cite{nvidia2025cosmos}. Rather than proposing a new renderer or image generator, we leverage SplatAD and Cosmos-Transfer2.5 to construct and validate a benchmark tailored for motion-planning evaluation.

\section{NAVSIM~v2+}
\label{sec:benchmark}
NAVSIM~v2+ builds directly on NAVSIM~v2~\cite{cao2025pseudosim}: it keeps its scenes, annotations, metrics and two-stage protocol unchanged and adds two sensor conditions, LiDAR for the second stage of navhard and synthetic night.%

\subsection{Synthetic LiDAR}
\label{sec:synth-lidar}

\begin{table*}[t]
\centering
\small
\begin{subtable}[t]{0.45\textwidth}
  \caption{Downstream check.}
  \label{tab:syn_quality}
  \centering
  \begin{tabular}{@{}llcc@{}}
  \toprule
  \textbf{Data} & \textbf{Stage} & \textbf{Perception mIoU} $\uparrow$ & \textbf{Planning EPDMS} $\uparrow$ \\
  \midrule
  Real & S1 & 50.6 & 73.7 \\
  Syn. & S1 & 49.6 & 72.4 \\
  \midrule
  Syn. & S2 & 41.2 & 41.4 \\
  \bottomrule
  \end{tabular}
\end{subtable}
\hfill
\begin{subtable}[t]{0.54\textwidth}
  \caption{LiDAR rendering comparison.}
  \label{tab:lidar_ablation}
  \centering
  \begin{tabular}{@{}lccc@{}}
  \toprule
  \textbf{Method} & \textbf{Chamfer (m$^2$)} $\downarrow$ & \textbf{F-score} $\uparrow$ & \textbf{Ray MedAE (m)} $\downarrow$ \\
  \midrule
  SplatAD~\cite{splatad} & 0.472 & 0.825 & 0.200 \\
  GS-LiDAR~\cite{jiang2025gslidar} & 0.813 & 0.755 & 0.220 \\
  RealEngine~\cite{jiang2025realengine} & 2.173 & 0.724 & 0.264 \\
  Ray-casting & 1.084 & 0.730 & 0.355 \\
  MTGS depth~\cite{li2025mtgs} & 2.164 & 0.610 & 0.478 \\
  \bottomrule
  \end{tabular}
\end{subtable}
\caption{Synthetic LiDAR evaluation. (a) Base planner on navhard with real and with synthetic LiDAR. (b) Rendering methods against real LiDAR.}
\label{tab:syn_lidar}
\end{table*}

\begin{figure}[t]
  \centering
  \includegraphics[width=\columnwidth]{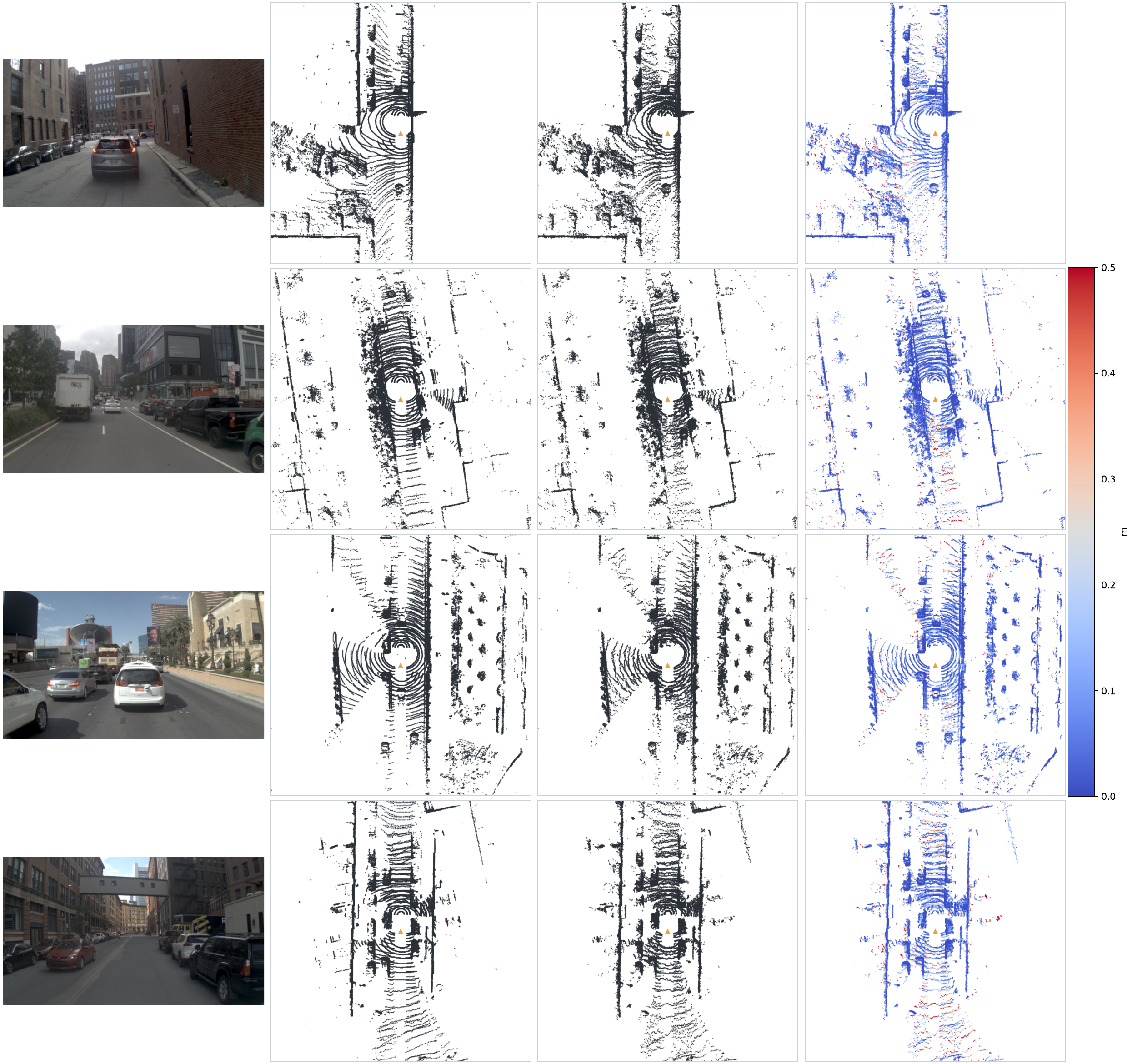}
  \caption{Synthetic vs.\ real LiDAR on held-out navhard sweeps with low error. Columns, left to right: front camera, real LiDAR, synthetic LiDAR, and the error of the synthetic points.}
  \label{fig:synth-vs-real}
\end{figure}

NAVSIM~v2 renders the cameras of its stage-2 scenes without accompanying LiDAR measurements, meaning that LiDAR-based planners cannot be evaluated during the second stage. We address this limitation by reconstructing every navhard test segment from the recorded camera and LiDAR logs, after which synthetic LiDAR sweeps are rendered at the corresponding stage-2 ego poses. Consequently, camera+LiDAR planners can be benchmarked directly within the official stage-2 evaluation protocol.

\paragraph{Reconstruction}
For each of the 76 navhard logs, we merge the time spans around its stage-1 scenes (1.5\,s before to 5.0\,s after each scene) into segments. This gives 225 segments that contain all 5{,}462 stage-2 scenes. Each segment is reconstructed with SplatAD~\cite{splatad}, a Gaussian-splatting method supervised by cameras and LiDAR, using data from the eight cameras at 2\,Hz and LiDAR sweeps at 10\,Hz (70 to 75 sweeps per segment), with 30k optimization steps. All annotated vehicles are modeled as rigid actors, including parked vehicles, because the reactive stage-2 scenes move vehicles away from their logged positions (median 3.95\,m for moving vehicles).
nuPlan releases only the merged point cloud of its five LiDARs, without the mounting pose of each sensor, so we estimate the five sensor origins from the data and model each sensor separately. Rendered sweeps are stored in the format of the recorded point cloud (intensity, sensor index, ring), so existing planners read them without changes.

\paragraph{Rendering stage-2 sweeps}
At a stage-2 frame, the ego vehicle takes $x$, $y$, and heading from the synthetic scene, and height, pitch, and roll from the log frame at the same time. Each vehicle actor is placed at its box in the synthetic scene. Pedestrians, cyclists and the static scene follow the log, because the synthetic annotations list only vehicles and static objects. One detail of the released data matters here: in the navhard stage-2 annotations, the $z$ entry of a vehicle box holds its heading and not its height, so we compute each vehicle's height from its logged pose. In total, we render 13{,}655 sweeps and place 193{,}792 vehicle boxes; every synthetic vehicle has a reconstructed actor.

\paragraph{Validation}
We follow the synthetic-data validation protocol of NAVSIM~v2~\cite{cao2025pseudosim}, which checks the rendering quality of the synthetic sensor and the behavior of a planner on it. For rendering quality, we hold out two sweeps of every segment from the reconstruction and compare the rendered sweep with the recorded one. \Cref{fig:synth-vs-real} shows held-out sweeps in BEV, where the error of a synthetic point is its distance to the nearest real point minus the spacing of the real points at that range; \cref{sec:suppl-lidar} shows them projected into the front camera and reports the error over all 225 segments. \Cref{tab:lidar_ablation} compares SplatAD with four alternatives on 8 scenes, the scale of the rendering comparison in NAVSIM~v2: GS-LiDAR~\cite{jiang2025gslidar}, RealEngine~\cite{jiang2025realengine}, ray-casting into the aggregated point cloud, and the depth rendered by MTGS~\cite{li2025mtgs}. SplatAD is the best on all three measures. For the planner, we use a pre-trained DiffusionDrive~\cite{liao2025diffusiondrive} as the base planner and evaluate it in three settings (\cref{tab:syn_quality}): stage~1 with the recorded LiDAR, stage~1 with the synthetic LiDAR rendered at the same poses, and stage~2 with the synthetic LiDAR. For each setting we report the mIoU of its BEV segmentation (drivable area, walkway and vehicle) and its planning score. On stage~1, replacing the recorded sweep with the synthetic one changes both by about one point, so the planner reads the synthetic LiDAR almost as it reads the recorded one. The stage-2 scores are lower, a pattern that NAVSIM~v2 also reports for its rendered cameras; stage~2 has no recorded counterpart, so only the synthetic setting exists there.

\subsection{Synthetic night}
\label{sec:synth-night}

\begin{table*}[t]
\centering
\small
\setlength{\tabcolsep}{5pt}
\begin{tabular}{@{}lcccccccccc@{}}
\toprule
& \multicolumn{2}{c}{\textbf{Image fidelity}}
& \multicolumn{4}{c}{\textbf{PDMS} $\uparrow$}
& \multicolumn{4}{c}{\textbf{EPDMS} $\uparrow$} \\
\cmidrule(lr){2-3} \cmidrule(lr){4-7} \cmidrule(lr){8-11}
& & & \multicolumn{2}{c}{LTF / TF} & \multicolumn{2}{c}{DD}
& \multicolumn{2}{c}{LTF / TF} & \multicolumn{2}{c}{DD} \\
\cmidrule(lr){4-5} \cmidrule(lr){6-7} \cmidrule(lr){8-9} \cmidrule(lr){10-11}
\textbf{Data} & FID $\downarrow$ & Edge F1 $\uparrow$
  & C & C+L & C & C+L & C & C+L & C & C+L \\
\midrule
Day & 120.8 & -- & 83.6 & 84.0 & 86.9 & 88.0 & 83.8 & 84.5 & 87.2 & 88.2 \\
Optical $-4$ EV & 98.8 & 0.639 & 74.8 & 78.9 & 76.8 & 84.9 & 75.7 & 80.2 & 78.2 & 85.7 \\
Syn.\ night & 87.0 & 0.923 & 77.4 & 81.1 & 80.9 & 85.7 & 78.1 & 81.9 & 81.8 & 86.3 \\
\midrule
\textit{$\Delta$ Syn.\ night $-$ Day} & & & \textit{$-$6.2} & \textit{$-$2.9} & \textit{$-$6.0} & \textit{$-$2.3} & \textit{$-$5.7} & \textit{$-$2.6} & \textit{$-$5.4} & \textit{$-$1.9} \\
\bottomrule
\end{tabular}
\caption{Validation of the synthetic night on navtest. Day: original images; Optical: darkening without a generative model; Syn.\ night: ours. LTF / TF: Latent TransFuser (C) and TransFuser (C+L); DD: DiffusionDrive.}
\label{tab:night_validation}
\end{table*}

\begin{figure*}[t]
  \centering
  \includegraphics[width=\textwidth]{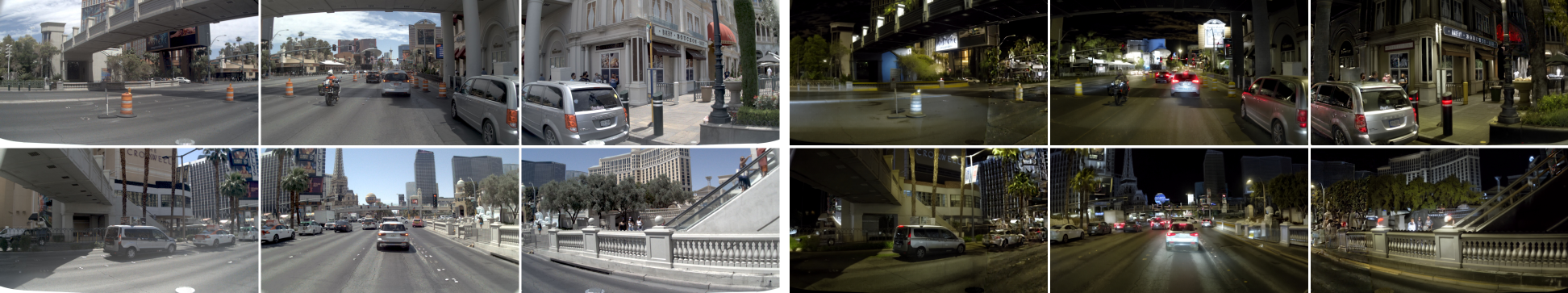}
  \caption{Synthetic night on navtest: original day images (left) and synthetic night (right).}
  \label{fig:synth-night}
\end{figure*}

\begin{table*}[t]
\centering
\small
\setlength{\tabcolsep}{4.5pt}
\begin{tabular}{@{}llcccccccccc@{}}
\toprule
& & \multicolumn{5}{c}{\textbf{Day}} & \multicolumn{5}{c}{\textbf{Synthetic night}} \\
\cmidrule(lr){3-7} \cmidrule(lr){8-12}
& & \multicolumn{2}{c}{navtest} & \multicolumn{3}{c}{navhard}
  & \multicolumn{2}{c}{navtest} & \multicolumn{3}{c}{navhard} \\
\cmidrule(lr){3-4} \cmidrule(lr){5-7} \cmidrule(lr){8-9} \cmidrule(lr){10-12}
\textbf{Method} & \textbf{Input}
  & PDMS $\uparrow$ & EPDMS $\uparrow$ & S1 $\uparrow$ & S2 $\uparrow$ & EPDMS $\uparrow$
  & PDMS $\uparrow$ & EPDMS $\uparrow$ & S1 $\uparrow$ & S2 $\uparrow$ & EPDMS $\uparrow$ \\
\midrule
LTF~\cite{chitta2022transfuser} & C & 83.3 & 83.6 & 67.3 & 36.9 & 25.0 & 77.4 & 78.1 & 62.0 & 40.4 & 26.1 \\
TransFuser~\cite{chitta2022transfuser} & C+L & 83.9 & 84.4 & 66.8 & 36.4 & 25.0 & 81.1 & 81.9 & 65.9 & 40.9 & 27.6 \\
\multicolumn{2}{l}{\textit{$\Delta$ (C+L $-$ C)}}
  & \textit{+0.6} & \textit{+0.8} & \textit{$-$0.5} & \textit{$-$0.5} & \textit{+0.0}
  & \textbf{+3.7} & \textbf{+3.8} & \textbf{+3.9} & \textbf{+0.5} & \textbf{+1.5} \\
\midrule
DiffusionDrive~\cite{liao2025diffusiondrive} & C & 86.6 & 86.9 & 70.9 & 38.0 & 26.9 & 81.0 & 81.9 & 64.9 & 42.5 & 28.0 \\
DiffusionDrive~\cite{liao2025diffusiondrive} & C+L & 88.0 & 88.2 & 73.7 & 41.4 & 30.7 & 85.7 & 86.3 & 74.9 & 42.5 & 31.6 \\
\multicolumn{2}{l}{\textit{$\Delta$ (C+L $-$ C)}}
  & \textit{+1.4} & \textit{+1.3} & \textit{+2.8} & \textit{+3.4} & \textit{+3.8}
  & \textbf{+4.7} & \textbf{+4.4} & \textbf{+10.0} & \textbf{+0.0} & \textbf{+3.6} \\
\bottomrule
\end{tabular}
\caption{Camera-only (C) vs.\ camera+LiDAR (C+L) planners in day and synthetic night. Each pair differs only in the LiDAR input. S1 / S2: stage-wise EPDMS of navhard.}
\label{tab:day-night}
\label{tab:paired}
\end{table*}

navtest and navhard contain only daytime driving.
We convert their camera images to night with Cosmos-Transfer2.5~\cite{nvidia2025cosmos}, a pre-trained generative model that follows a control map, without fine-tuning; on navhard, this covers the recorded stage-1 frames and the rendered stage-2 frames.
We convert the three front cameras and the rear camera of the current frame, which are the only images read by the planners we evaluate.
The side cameras, the past frames, the LiDAR and all annotations are unchanged, so the scenes and the scoring are those of the day benchmark (\cref{fig:synth-night}).

\paragraph{Single-view conversion}
Each image is converted at its native resolution (1920$\times$1080) as a single frame with 20 denoising steps.
The control map is the Canny edge map of the day image, which fixes the scene structure.
We use low thresholds (20 and 40): with the common ones (100 and 200), the map has few edges in plain scenes, and the model then changes the road layout or the vehicles there.
The night appearance comes from a text prompt and from one real night image of nuScenes~\cite{caesar2020nuscenes}, given as the style reference of every scene.
The reference is necessary: without it, the model takes its style from the input frame, which is the day image.

\paragraph{Consistency across cameras}
Independent conversions give each camera its own lighting and colors.
We therefore generate the front camera first.
For the front-left and front-right cameras, we warp the night result of the front camera into their view with a dense depth map and keep the warped pixels fixed during all denoising steps.
This fixes the field of view shared with the front camera (about 9$^\circ$ on each side); the rest of the image follows the camera's own edge map with the same reference and prompt.
The depth map is the relative disparity of Video Depth Anything~\cite{chen2025vda}, fitted to the LiDAR points projected into the image.
The rear camera shares no field of view with the front cameras and is converted independently with the same reference and prompt.

\paragraph{Traffic lights}
The model tends to repaint green signals red, and a color named in the prompt does not prevent this.
We detect the lit red and green lenses in the day image, paste them as bright spots on a darkened copy of it, and keep a disc around each lens fixed during generation.

\paragraph{Quality gates}
Every converted scene is checked automatically, with thresholds that we fixed on 245 calibration scenes before the full conversion.
The image gates reject a black or flat image, an image as bright as day (mean $L^*$ above 25), blown highlights (more than 3\% of the pixels with $L^*$ above 85), lost structure (correlation of the fine detail with the day image below $-$0.35), a CIELAB difference above 9 between neighboring cameras in their shared field of view, and a signal that changed from green to red.
A scene that fails an image gate is generated again, at most twice.
The object gate checks that vehicles survive the conversion: for each annotated vehicle between 3 and 40\,m that moves or is on the ego path, SigLIP~\cite{zhai2023siglip} classifies the image crop of its box, and the scene fails if a vehicle that is recognized in the day image is not recognized in the night image.
A navtest scene that fails the object gate is also generated again, at most twice.
The rear camera passes the same gates, except the signal check.
Scenes that still fail an automatic gate are removed.
After the automatic gates, we perform a manual inspection.
This leaves 10{,}982 of the 12{,}146 navtest scenes (90.4\%) and 5{,}672 of the 5{,}912 navhard scenes; on navhard, we score the 188 of the 225 scene pairs whose two stage-1 scenes remain, with their remaining stage-2 scenes.
Night scores are reported on these scenes and day scores on all scenes.

\paragraph{Validation}
We validate the synthetic night images in two ways (\cref{tab:night_validation}), on the 10{,}684 night scenes for which the optical control below exists; all planners are trained on real day data.
First, we measure image fidelity on a stratified sample of 1{,}845 of these scenes: FID to 3{,}000 real night images of nuScenes and the median edge F1 to the edge map of the original day image, which indicates how much scene structure is preserved.
As a control, we darken the day images optically by $-4$\,EV, which involves no generative model.
Synthetic night is closer to real night than the optical control (FID 87.0 vs.\ 98.8) and preserves more scene structure (edge F1 0.923 vs.\ 0.639).
Second, we check that planners respond to synthetic night as they do to the optical control.
Under both conditions the degradation follows the same pattern: camera-only planners lose 5.4--6.2 points (PDMS and EPDMS) on synthetic night and 8.1--10.1 under the optical control, whereas camera+LiDAR planners lose only 1.9--2.9 and 2.5--5.1 points (PDMS and EPDMS), respectively.
The drop on synthetic night is therefore consistent with reduced visibility rather than with generation artifacts.

\section{FuseDrive: a camera+LiDAR planner}
\label{sec:method}

We evaluate existing planners and our own planner, FuseDrive, on NAVSIM~v2+ (\cref{sec:experiments}).
FuseDrive proposes many trajectories and selects one with a critic trained against the planning metric; \cref{sec:mechanism} shows that the gain from LiDAR is mostly drivable-area compliance, which this critic scores for every proposal.
It combines existing components, so we describe it briefly.

\begin{figure*}[t]
  \centering
  \includegraphics[width=\textwidth]{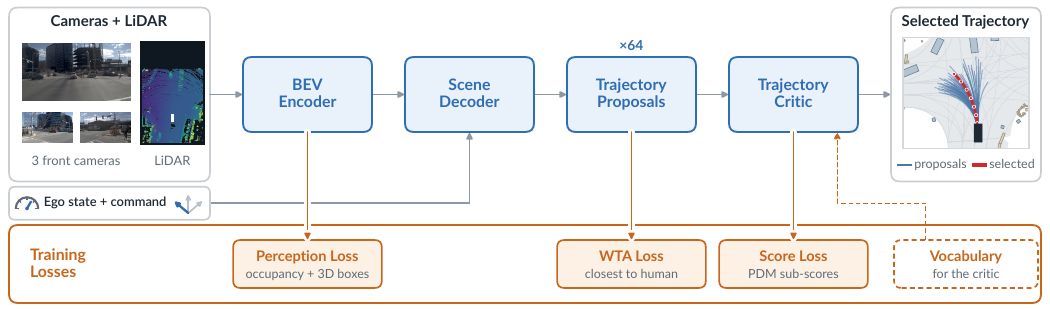}
  \caption{FuseDrive architecture. A proposal decoder outputs candidate trajectories from the fused camera and LiDAR BEV, and a critic selects the plan. Orange: used only in training.}
  \label{fig:architecture}
\end{figure*}

\paragraph{Architecture}
FuseDrive (\cref{fig:architecture}) builds on DAOcc~\cite{yang2025daocc} and DiffusionDrive~\cite{liao2025diffusiondrive}.
It takes the three front cameras (704$\times$256), the current LiDAR sweep with three past sweeps, the ego velocity and acceleration, and the driving command; it uses no route, map or past images.
A BEV encoder fuses camera and LiDAR features into a BEV map ($\pm$54\,m).
A scene decoder attends from an ego query and agent queries to the BEV tokens and to a status token (command and ego state).
A proposal decoder with 64 queries outputs 64 proposals of 8 poses each.
A critic predicts the PDM~\cite{dauner2023parting} sub-scores of every proposal (NC, DAC, TTC, C, EP, DDC), and the proposal with the highest combined score is the plan.

\paragraph{Training}
Three losses are used on navtrain: a perception loss (3D occupancy and detection heads on the BEV map), a winner-take-all L1 loss between the human trajectory and the closest proposal, and a score loss, the binary cross-entropy between the predicted sub-scores and those of the PDM simulator for each proposal.
The proposals are detached before the critic but the scene features are not, so the score loss also trains the encoder and the scene decoder; the simulator is not used at inference.
The critic is trained on the 64 proposals and, in the same way, on 64 trajectories per scene from a fixed vocabulary of 16{,}384 trajectories~\cite{li2025ztrs}: 16 close to the human trajectory, 16 random ones, and the 32 that the critic currently scores highest among 2{,}048 random ones.
Training has two stages on navtrain.
In the first, the perception network (BEV encoder with detection and occupancy heads) is trained for 10 epochs with 3D object detection and 3D occupancy.
The occupancy labels are those of OpenScene~\cite{openscene2023}, to which we add a drivable-surface class derived from the HD map.
The image backbone starts from ImageNet weights and all other parts are trained from scratch.
In the second, all parts are trained jointly for 30 epochs with the three losses.

\paragraph{Inference}
On navtest, the sub-scores are combined with the PDMS formula and the best of the 64 proposals is the plan; PDMS and EPDMS are computed from this one output, by day and under synthetic night.
On navhard, they are combined with the NAVSIM~v2 selection weights of DrivoR~\cite{kirby2026drivor}, and the selection is refined with TOAD~\cite{xu2026toad}.

\section{Experiments}
\label{sec:experiments}
\begin{table}[t]
\centering
\footnotesize
\setlength{\tabcolsep}{4.5pt}
\begin{tabular}{l cc cc cc}
\toprule
 & \multicolumn{2}{c}{EPDMS $\uparrow$} & \multicolumn{2}{c}{DAC $\uparrow$ (\%)} & \multicolumn{2}{c}{Boundary error $\downarrow$ (m)} \\
\cmidrule(lr){2-3}\cmidrule(lr){4-5}\cmidrule(lr){6-7}
Input & Tight & Wide & Tight & Wide & 0--4 m & 28--32 m \\
\midrule
C & 80.8 & 93.8 & 88.9 & 100.0 & 0.59 & 1.42 \\
C+L & 83.9 & 93.7 & 91.9 & 100.0 & 0.64 & 1.05 \\
\midrule
$\Delta$ & \textbf{+3.1} & $-$0.1 & \textbf{+3.0} & 0.0 & +0.05 & \textbf{$-$0.37} \\
\bottomrule
\end{tabular}
\caption{DiffusionDrive on navtest. Tight / wide: reference path closest to / farthest from the road edge. $\Delta$: C+L $-$ C.}
\label{tab:mechanism}
\end{table}

\begin{figure*}[t]
  \centering
  \includegraphics[width=\textwidth]{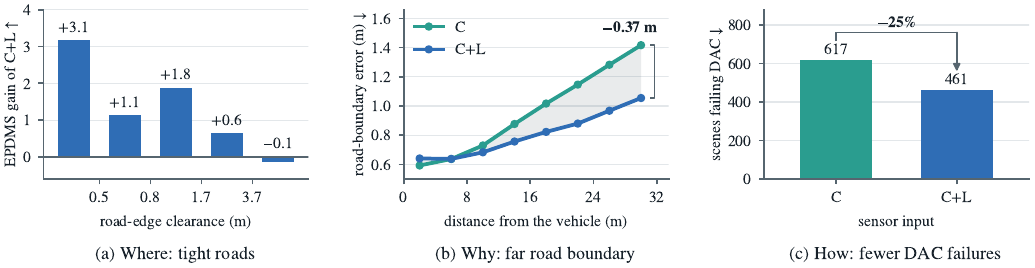}
  \caption{DiffusionDrive with camera only (C) and with camera+LiDAR (C+L) on navtest. (a)~EPDMS gain of C+L by road-edge clearance of the reference path. (b)~Road-boundary error in the BEV map against distance. (c)~Scenes failing drivable-area compliance (DAC).}
  \label{fig:boundary}
\end{figure*}

\begin{figure*}[t]
  \centering
  \includegraphics[width=\textwidth]{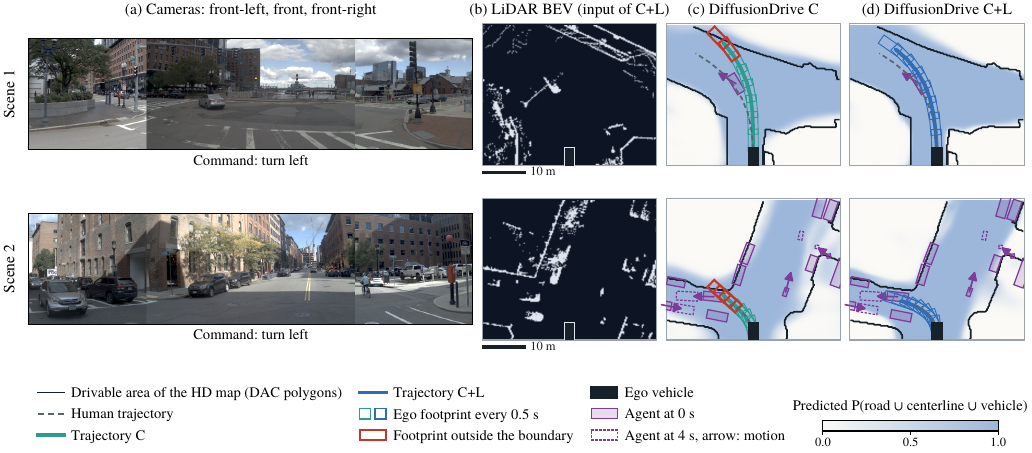}
  \caption{Inside DiffusionDrive on two navtest scenes. (a)~Camera input and driving command. (b)~LiDAR BEV input of C+L. (c), (d)~Predicted drivable probability, drivable area of the HD map, agents and planned trajectory of C and C+L.}
  \label{fig:bev-road-map}
\end{figure*}

\begin{figure}[t]
  \centering
  \includegraphics[width=0.9\columnwidth]{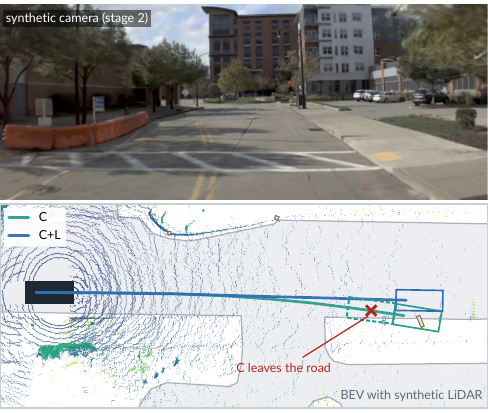}
  \caption{A navhard stage-2 scene where the road narrows. Top: synthetic camera. Bottom: BEV with our synthetic LiDAR and the trajectories of DiffusionDrive (C, C+L).}
  \label{fig:navhard-cl}
\end{figure}

We first ask whether LiDAR helps end-to-end planners, by day and under synthetic night (\cref{sec:lidar-help}), and where the gain comes from (\cref{sec:mechanism}).
We then compare FuseDrive with the state of the art (\cref{sec:sota}) and ablate it (\cref{sec:ablation}).

\subsection{Evaluation protocol}
\label{sec:setup}

We report PDMS (NAVSIM v1~\cite{dauner2024navsim}) and EPDMS (NAVSIM v2~\cite{cao2025pseudosim}) on navtest (12,146 scenes) and the combined two-stage EPDMS on navhard.
Paired comparisons differ only in the LiDAR input and are trained on real day data.
NAVSIM~v2+ provides synthetic LiDAR for navhard and synthetic-night versions of navtest and navhard, so any planner can be evaluated under these conditions directly.
We conduct our experiments on representative recent end-to-end planners that are widely referred to in the literature, and for which we can directly obtain results under these conditions.
Specifically, we evaluate TransFuser and Latent TransFuser~\cite{chitta2022transfuser}, DiffusionDrive~\cite{liao2025diffusiondrive}, DrivoR~\cite{kirby2026drivor}, ZTRS~\cite{li2025ztrs}, GTRS-Dense~\cite{li2025gtrs}, SparseDriveV2~\cite{sun2026sparsedrivev2}, and FPD-Drive~\cite{chen2026fpddrive}.
All results are obtained with the official checkpoints, except for the camera-only variant of DiffusionDrive, which we retrain following the official recipe with the LiDAR features replaced by a learned latent, as in Latent TransFuser.

\subsection{Does LiDAR help?}
\label{sec:lidar-help}

Each pair in \cref{tab:day-night} differs only in the LiDAR input: TransFuser (C+L) is compared with Latent TransFuser (LTF, C), and DiffusionDrive with its camera-only variant.

\paragraph{Daytime}
With LiDAR, DiffusionDrive gains +1.4 PDMS and +1.3 EPDMS on navtest and +3.8 EPDMS on navhard, where both stages improve (+2.8 and +3.4).
TransFuser gains less on navtest (+0.6 PDMS and +0.8 EPDMS) and nothing on navhard (+0.0).
The daytime benefit therefore depends on whether the architecture uses its LiDAR input.

\paragraph{Synthetic night}
Under synthetic night, both pairs gain more than by day on navtest: +3.7 PDMS for TransFuser and +4.7 for DiffusionDrive. On navhard, they gain +1.5 and +3.6 EPDMS.
The gap widens because the camera-only planner of each pair loses more from day to synthetic night: on navtest, 5.9 PDMS for LTF and 5.6 for the camera-only DiffusionDrive, against 2.8 and 2.3 for their camera+LiDAR counterparts.
On navhard, the night gain is in stage~1 (+3.9 and +10.0), whose cameras are recorded images, and is small in stage~2 (+0.5 and +0.0).
The rendered stage-2 cameras have less fine detail than recorded images, the night conversion restores part of it, and the camera-only planners lose less there.

\begin{table*}[t]
\centering
\small
\setlength{\tabcolsep}{3pt}
\resizebox{\textwidth}{!}{%
\begin{tabular}{@{}llcccccccccccc@{}}
\toprule
\multicolumn{2}{@{}l}{\textbf{NAVSIM v2+}} & \multicolumn{5}{c}{\textbf{Day}} & \multicolumn{5}{c}{\textbf{Synthetic night}} & \multicolumn{2}{c}{\textbf{Mean}} \\
\cmidrule(lr){3-7} \cmidrule(lr){8-12} \cmidrule(lr){13-14}
& & \multicolumn{2}{c}{navtest} & \multicolumn{3}{c}{navhard} & \multicolumn{2}{c}{navtest} & \multicolumn{3}{c}{navhard} & \multicolumn{2}{c}{navtest} \\
\cmidrule(lr){3-4} \cmidrule(lr){5-7} \cmidrule(lr){8-9} \cmidrule(lr){10-12} \cmidrule(lr){13-14}
\textbf{Method} & \textbf{Input}
  & PDMS $\uparrow$ & EPDMS $\uparrow$ & S1 $\uparrow$ & S2 $\uparrow$ & EPDMS $\uparrow$
  & PDMS $\uparrow$ & EPDMS $\uparrow$ & S1 $\uparrow$ & S2 $\uparrow$ & EPDMS $\uparrow$ & PDMS $\uparrow$ & EPDMS $\uparrow$ \\
\midrule
ZTRS~\cite{li2025ztrs} & C & 86.9 & 84.8 & 78.9 & \underline{60.7} & 48.1 & 82.6 & 80.8 & 73.6 & \textbf{60.6} & \underline{45.1} & 84.8 & 82.8 \\
GTRS-Dense~\cite{li2025gtrs} & C & 88.1 & 84.8 & 76.5 & 58.8 & 45.4 & 82.9 & 79.6 & 71.5 & 56.2 & 41.4 & 85.5 & 82.2 \\%
SparseDriveV2~\cite{sun2026sparsedrivev2} & C & 92.2 & \underline{90.4} & \underline{81.7} & 50.0 & 40.6 & \underline{89.8} & \underline{88.5} & \textbf{79.7} & 53.4 & 42.5 & 91.0 & \underline{89.5} \\
DrivoR~\cite{kirby2026drivor} & C & \textbf{93.7} & 90.1 & 80.9 & 59.4 & \underline{48.3} & \underline{89.8} & 87.7 & 75.3 & 57.1 & 43.3 & \underline{91.7} & 88.9 \\
\textcolor{gray}{DrivoR$^\dagger$~\cite{kirby2026drivor}} & \textcolor{gray}{C} & \textcolor{gray}{94.6} & \textcolor{gray}{90.2} & \textcolor{gray}{84.2} & \textcolor{gray}{64.6} & \textcolor{gray}{54.6} & \textcolor{gray}{88.5} & \textcolor{gray}{85.8} & \textcolor{gray}{74.1} & \textcolor{gray}{62.8} & \textcolor{gray}{46.9} & \textcolor{gray}{91.5} & \textcolor{gray}{88.0} \\
\textcolor{gray}{FPD-Drive$^\dagger$~\cite{chen2026fpddrive}} & \textcolor{gray}{C} & \textcolor{gray}{94.8} & \textcolor{gray}{89.0} & \textcolor{gray}{83.6} & \textcolor{gray}{65.1} & \textcolor{gray}{54.6} & \textcolor{gray}{87.6} & \textcolor{gray}{84.0} & \textcolor{gray}{76.7} & \textcolor{gray}{63.1} & \textcolor{gray}{48.8} & \textcolor{gray}{91.2} & \textcolor{gray}{86.5} \\
\midrule
TransFuser~\cite{chitta2022transfuser} & C+L & 83.9 & 84.4 & 66.8 & 36.4 & 25.0 & 81.1 & 81.9 & 65.9 & 40.9 & 27.6 & 82.5 & 83.1 \\
DiffusionDrive~\cite{liao2025diffusiondrive} & C+L & 88.0 & 88.2 & 73.7 & 41.4 & 30.7 & 85.7 & 86.3 & 74.9 & 42.5 & 31.6 & 86.9 & 87.2 \\
\rowcolor{gray!15}
\multicolumn{1}{@{}>{\columncolor{gray!15}[0pt][\tabcolsep]}l}{Ours}
  & C+L & \underline{93.2} & \textbf{91.4} & \textbf{82.2} & \textbf{62.5} & \textbf{51.2} & \textbf{90.9} & \textbf{89.6} & \underline{79.2} & \underline{59.6} & \textbf{47.9} & \textbf{92.1}
  & \multicolumn{1}{>{\columncolor{gray!15}[\tabcolsep][0pt]}c@{}}{\textbf{90.5}} \\
\bottomrule
\end{tabular}%
}
\caption{Comparison with the state of the art in day and synthetic night. Best in bold, second best underlined. Gray ($\dagger$): trained with additional SimScale synthetic data, not ranked. S1 / S2: stage-wise EPDMS of navhard. Mean: average of day and synthetic night.}
\label{tab:sota-night}
\end{table*}

\begin{table}[t]
\centering
\small
\setlength{\tabcolsep}{3pt}
\begin{tabular}{@{}lccccc@{}}
\toprule
\textbf{Variant} & \textbf{LiDAR} & PDMS $\uparrow$ & EPDMS $\uparrow$ & EP $\uparrow$ & DAC fail.\ $\downarrow$ \\
\midrule
FuseDrive & \checkmark & 92.5 & 91.1 & 93.0 & 210 \\
w/o LiDAR &  & 91.9 & 90.2 & 91.2 & 227 \\
\bottomrule
\end{tabular}
\caption{Ablation of FuseDrive on navtest. EP: ego progress; DAC fail.: scenes failing drivable-area compliance.}
\label{tab:ablation}
\end{table}

\subsection{Where and why LiDAR helps}
\label{sec:mechanism}

Most of the daytime gain from LiDAR is drivable-area compliance (DAC): with LiDAR, the planner leaves the road less often.
We analyze the DiffusionDrive pair on navtest to find where the gain arises and why (\cref{tab:mechanism,fig:boundary}).

\paragraph{Where: tight roads}
We group the scenes by how close the reference path of the scene comes to the road edge (\cref{fig:boundary}a).
The reference path is that of the rule-based PDM-Closed planner~\cite{dauner2023parting}, which NAVSIM computes for every scene and which does not depend on either model; tight and wide roads are the fifths of the scenes with the smallest and the largest clearance.
The gain, in EPDMS and in DAC alike, is largest where this clearance is smallest (+3.1 EPDMS in the tightest fifth of the scenes) and disappears on wide roads, where both planners always stay on the road.
LiDAR thus helps where the road leaves little room.

\paragraph{Why: the far road boundary}
To see where the planner believes the road ends, we read the road boundary from the BEV semantic map that DiffusionDrive predicts as an auxiliary task (\cref{fig:boundary}b); its error is the mean absolute position error of the predicted boundary at a given distance from the vehicle.
Next to the vehicle, C and C+L locate the boundary similarly well; far ahead, C+L is more precise (0.37\,m less error at 28--32\,m).
This matches the sensors: range estimated from images becomes less accurate with distance, whereas LiDAR measures it directly.
\Cref{fig:bev-road-map} shows this map in two left turns on navtest in which C fails DAC and C+L passes it; the outline is the drivable area of the HD map that DAC checks, and the boxes are the other agents.
Far ahead, the road predicted by C+L follows this area more closely, most visibly in the second scene, and only the trajectory of C leaves it, in the last second of the horizon.

\paragraph{How: fewer drivable-area failures}
With a more precise far boundary, fewer planned trajectories leave the road: C+L fails DAC in 25\% fewer scenes than C (\cref{fig:boundary}c).
\Cref{fig:navhard-cl} shows such a case on navhard stage~2 with our synthetic LiDAR: C leaves the road and C+L keeps the lane.
FuseDrive (\cref{sec:method}) builds on these findings.

\begin{figure*}[t]
  \centering
  \includegraphics[width=\textwidth]{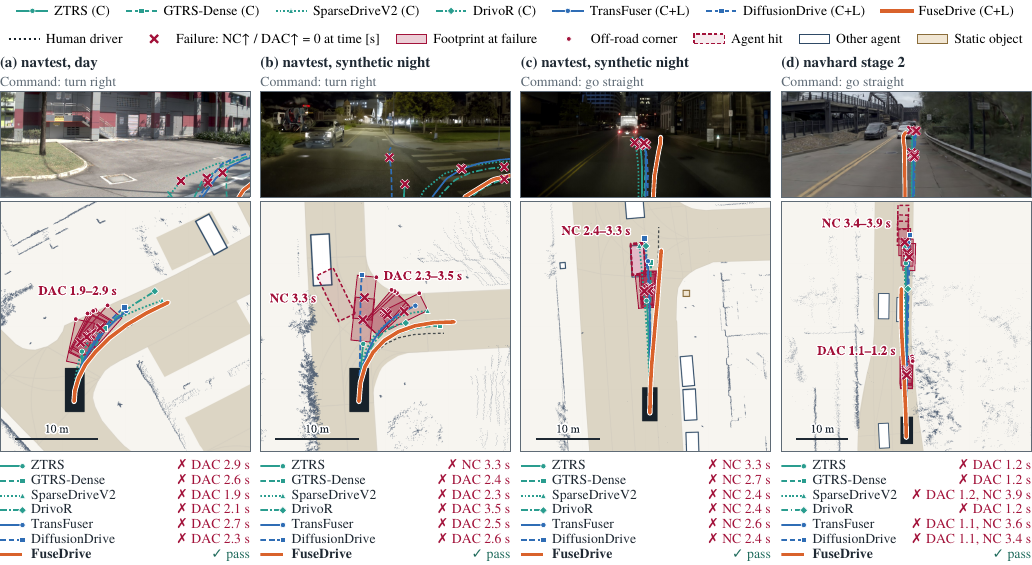}
  \caption{Four selected scenes with the trajectories of FuseDrive and the compared planners: (a) navtest by day, (b, c) navtest under synthetic night, (d) navhard stage~2. Top: front camera with the planned trajectories. Middle: BEV with LiDAR, drivable area and the footprint of each planner at its failure. Bottom: NC and DAC result of each planner.}
  \label{fig:planner-cases}
\end{figure*}

\subsection{Comparison with the state of the art}
\label{sec:sota}
On navtest, FuseDrive has the highest synthetic-night PDMS and EPDMS (90.9 and 89.6) and the highest PDMS and EPDMS averaged over day and synthetic night (92.1 and 90.5; \cref{tab:sota-night}).
On navhard, the planners trained with SimScale data lead by day and FPD-Drive leads under synthetic night (48.8), where FuseDrive is second (47.9); by day and under synthetic night, FuseDrive is the best planner trained without SimScale data.
\Cref{fig:planner-cases} shows four selected scenes in which FuseDrive passes the no-collision (NC) and DAC checks and each of the other six planners of \cref{tab:sota-night} (gray rows excluded) fails at least one of them.
The failure markers and footprints come from the official scorer, re-run on the stored trajectories.
In the two right turns (a, b), most planners leave the drivable area during the turn; in (c), all six run into a stopped vehicle under synthetic night; in the navhard stage-2 scene (d), all six leave the drivable area within 1.2\,s, and three of them also collide later.
These scenes illustrate failure modes and do not represent the whole benchmark.

\subsection{Ablation}
\label{sec:ablation}
We ablate FuseDrive on navtest (\cref{tab:ablation}).
The runs of this section train the critic on the proposals only, without the vocabulary trajectories of \cref{sec:method}.

\paragraph{Without LiDAR}
We replace the LiDAR features of the BEV encoder by one learned constant, as Latent TransFuser does, and retrain the model with cameras only.
FuseDrive then loses 0.6 PDMS and 0.9 EPDMS.
The loss is mostly ego progress (93.0 to 91.2); the number of scenes that fail drivable-area compliance changes little (210 against 227).

\section{Discussion \& Conclusion}
\label{sec:conclusion}
We presented NAVSIM~v2+, which extends NAVSIM~v2 with validated synthetic LiDAR for the second stage of navhard and with synthetic-night versions of navtest and navhard, so that camera+LiDAR planners can be evaluated where LiDAR is expected to matter.
With planner pairs that differ only in the LiDAR input, LiDAR improves daytime planning when the architecture uses it, and under synthetic night on navtest the camera-only planner of each pair degrades more than twice as much as its camera+LiDAR counterpart.
The gain is mostly drivable-area compliance: LiDAR makes the far road boundary more precise, so fewer planned trajectories leave the road where it is tight.
FuseDrive, a camera+LiDAR planner whose critic scores drivable-area compliance for every proposal, obtains the highest navtest scores averaged over day and synthetic night among the evaluated planners.
NAVSIM~v2+ exists only because NAVSIM and NAVSIM~v2 are openly released, and we hope that it is used alongside them.%

\paragraph{Future work}
On navhard, the camera-only planners trained with SimScale data remain ahead of FuseDrive by day, and one of them under synthetic night (\cref{tab:sota-night}).
SimScale, like the second stage of navhard, renders cameras only.
We will therefore extend the synthetic LiDAR to the SimScale training data and study whether co-training with it closes this gap for camera+LiDAR planners.

{
    \small
    \bibliographystyle{ieeenat_fullname}
    \bibliography{arxiv}%
}

\clearpage

\appendix
\setcounter{table}{0}
\setcounter{figure}{0}
\renewcommand{\thetable}{A\arabic{table}}
\renewcommand{\thefigure}{A\arabic{figure}}
\renewcommand{\theHtable}{A\arabic{table}}
\renewcommand{\theHfigure}{A\arabic{figure}}

\section{Synthetic LiDAR}
\label{sec:suppl-lidar}

\begin{figure*}[!ht]
  \centering
  \includegraphics[width=\textwidth]{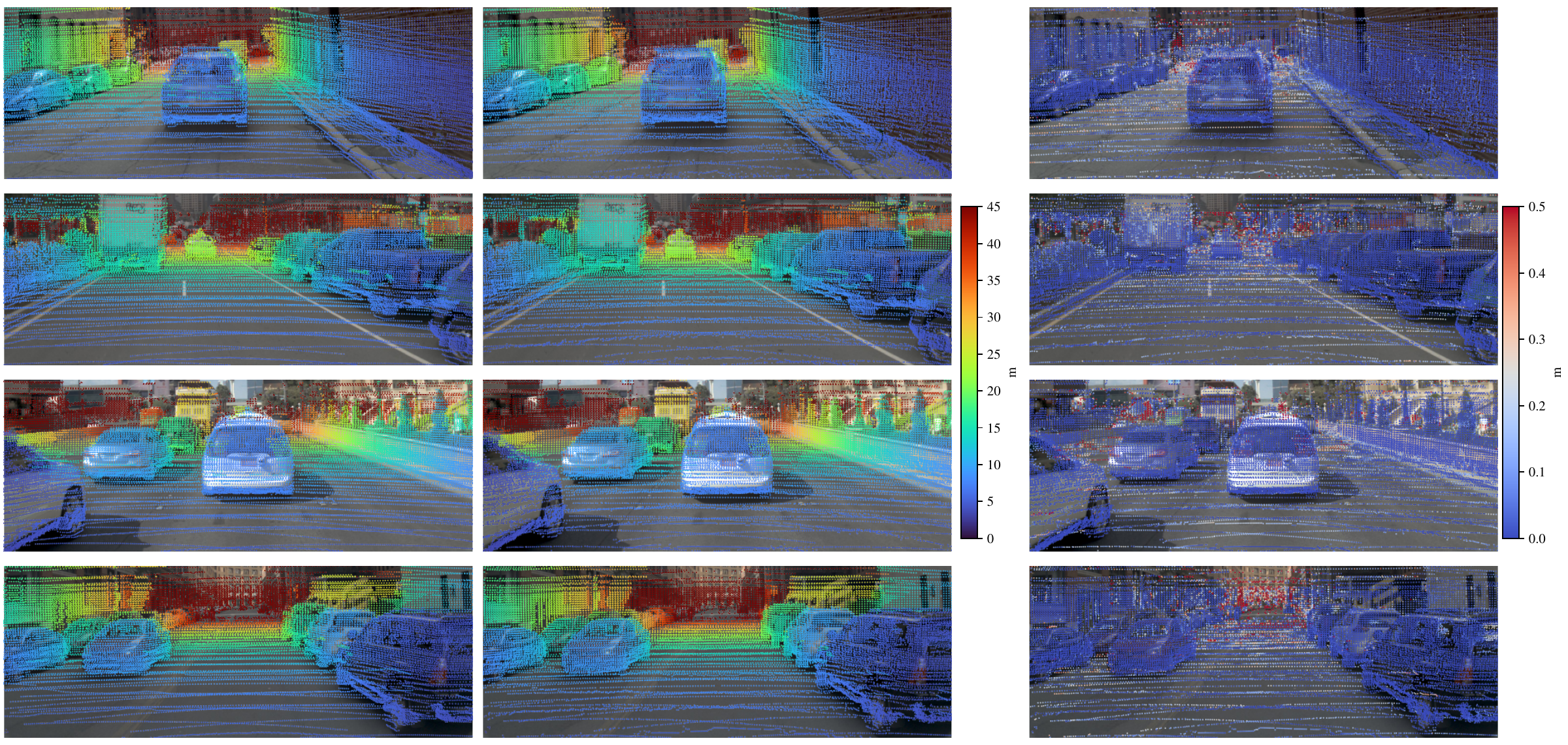}
  \caption{Real and synthetic LiDAR projected into the front camera for four navhard scenes: real LiDAR colored by depth (0--45\,m), the synthetic LiDAR projected the same way, and the per-point error between them (0--0.5\,m).}
  \label{fig:lidar-camera}
\end{figure*}

\begin{figure}[!ht]
  \centering
  \includegraphics[width=\columnwidth]{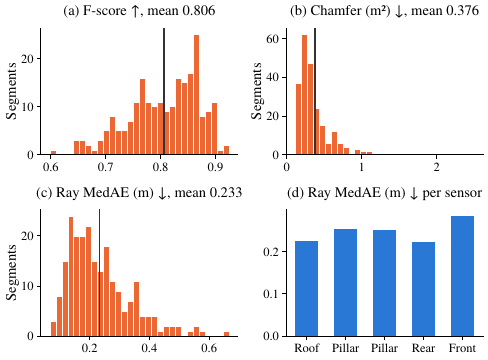}
  \caption{Held-out fidelity over all 225 navhard segments (450 sweeps): per-segment F-score, Chamfer and ray MedAE, and per-sensor error.}
  \label{fig:lidar-fidelity}
\end{figure}

\Cref{fig:lidar-camera} complements \cref{fig:synth-vs-real}. It projects the recorded and synthetic sweeps of held-out navhard frames onto the front camera, with the error of each synthetic point as defined in \cref{sec:synth-lidar}.
\Cref{fig:lidar-fidelity} reports the held-out error over all 225 segments, two held-out sweeps per segment, and for each of the five sensors (roof, two A-pillars, rear and front bumpers).

\paragraph{Sensor model}
nuPlan stores the sweeps of its five LiDARs as one merged point cloud with a sensor index and a ring index per point, but without the mounting pose of the sensors.
We estimate the origin and the tilt of each sensor from 240 recorded sweeps of 24 logs, with a least-squares fit in which the points of every ring must lie on a cone around the sensor axis (\cref{tab:lidar-sensors}).
The fit also gives the elevation of every ring and the azimuth step (0.4$^\circ$).
Rays that the ego body blocks are identified by their return rate over these sweeps and are left out.
Fitted again on 52 other navhard logs, every origin moves by less than 4\,cm, and the two bumper sensors lie at the bumpers of the vehicle (within 1\,cm of the rear bumper and 15\,cm inside the front bumper, whose positions are given by the nuPlan vehicle model).

\begin{table}[!ht]
\centering
\small
\begin{tabular}{@{}lcc@{}}
\toprule
\textbf{Sensor} & \textbf{Rings} & \textbf{Origin $x$, $y$, $z$ (m)} \\
\midrule
Roof & 40 & 1.41, $-$0.02, 1.63 \\
A-pillar, left & 40 & 2.43, 0.89, 1.06 \\
A-pillar, right & 40 & 2.42, $-$0.91, 1.09 \\
Rear bumper & 20 & $-$1.14, $-$0.28, 0.62 \\
Front bumper & 20 & 3.90, $-$0.03, 0.05 \\
\bottomrule
\end{tabular}
\caption{Estimated LiDAR sensor model. Origins in the ego frame (rear axle).}
\label{tab:lidar-sensors}
\end{table}

\paragraph{Rendering}
A synthetic sweep is rendered on the rays of the recorded sensors: for each sensor, every ring at every azimuth step from the estimated origin, without the blocked rays.
The range of a ray is the median depth of the reconstruction along it, and the ray-drop output of SplatAD decides whether the ray returns a point; the rays of the recorded sweeps without a return supervise this output during the reconstruction.
Each of the four frames of a stage-2 scene is rendered with its own ego pose and vehicle boxes, and a vehicle that the synthetic frame does not list is removed.

\paragraph{Held-out evaluation}
The two held-out sweeps of a segment and the camera images within 60\,ms of them are excluded from the reconstruction.
All measures compare the points between 0.2 and 80\,m from the ego vehicle.
Chamfer is the sum of the mean squared nearest-neighbor distances from the synthetic to the recorded points and back.
The F-score is the harmonic mean of the shares of synthetic and of recorded points whose squared nearest-neighbor distance is below 0.05\,m$^2$ (0.22\,m).
For Ray MedAE, the points of both sweeps are assigned to the rays of the sensor model, and the error is the median absolute range difference over the rays that return a point in both sweeps.
\Cref{tab:lidar-settings} lists the settings of the reconstruction and the rendering that are not given in \cref{sec:synth-lidar}; all other settings of SplatAD are its defaults.

\begin{table}[!ht]
\centering
\small
\begin{tabularx}{\columnwidth}{@{}lY@{}}
\toprule
\textbf{Setting} & \textbf{Value} \\
\midrule
Sensor model & 240 sweeps of 24 logs; soft-L1 loss; ego-body mask: ring and 1$^\circ$ azimuth cells with returns in fewer than 5\% of the sweeps \\
Held-out sweeps & The sweeps 1.5\,s and 4.5\,s after the start of each segment \\
Camera input & 1920$\times$1080, undistorted \\
LiDAR input & Points within 0.5\,m of a sensor removed; rays without a return supervised as returns at 2{,}000\,m \\
Actors & Annotated tracks at 20\,Hz; boxes padded by 0.25, 0.25 and 0.1\,m; trajectories optimized \\
Gaussians & MCMC densification, at most 5\,M; 2\,M initial points \\
Loss weights & SSIM 0.2, depth 0.1, line of sight 0.1, intensity 1.0, ray drop 0.1 \\
Appearance & Embedding of dimension 8 per sensor \\
Rendering & Return if the ray-drop probability is at most 0.5 and the range is above 0.2\,m; far plane 300\,m \\
\bottomrule
\end{tabularx}
\caption{Settings of the LiDAR reconstruction and rendering.}
\label{tab:lidar-settings}
\end{table}

\section{Synthetic night}
\label{sec:suppl-night}

The night conversion follows \cref{sec:synth-night}.
The same settings, text prompt and style reference (a night image of nuScenes scene 1071) are used for every scene of navtest and navhard, for the recorded stage-1 frames and for the rendered stage-2 frames.

\paragraph{Text prompt}
\emph{``A realistic dashcam photograph of the same street late at night. Very dark, underexposed scene with an almost black sky and unlit buildings; only a few dim street lamps and the red taillights and white headlights of vehicles give light. Natural colors, sharp details.''}

\paragraph{Generation}
\Cref{tab:night-settings} lists the settings of the conversion that are not given in \cref{sec:synth-night}.
The control map is computed on the whole day image, without masks or smoothing.
Outside the regions that are fixed for the consistency across cameras and for the traffic lights, the generation starts from noise, so the brightness and the colors of the day image do not enter the night image.

\paragraph{Consistency across cameras}
For the front-left and front-right cameras, Video Depth Anything~\cite{chen2025vda} predicts the relative depth of the day image, and its scale and shift are fitted to the LiDAR points projected into the image; in stage~2 of navhard, these are the points of our synthetic LiDAR.
Every pixel is lifted to 3D with this depth and projected into the front camera, where the night result is sampled; pixels closer than 3\,m are not used.
The warped region is fixed at every denoising step by replacing it with the noised encoding of the warped image.

\paragraph{Traffic lights}
The lit lenses are found in the day image as saturated red or green regions above the horizon.
They are drawn at full brightness on a copy of the day image darkened by 5.5\,EV, and a disc around each lens is fixed to this copy at every denoising step, in the same way as the warped region.

\begin{table}[!ht]
\centering
\small
\begin{tabularx}{\columnwidth}{@{}lY@{}}
\toprule
\textbf{Setting} & \textbf{Value} \\
\midrule
Model & Cosmos-Transfer2.5 (2B), edge control \\
Sampling & Rectified flow, UniPC solver, shift 5; guidance scale 3; control weight 1 \\
Style reference & nuScenes scene 1071, front camera, at 960$\times$540 \\
Depth & Video Depth Anything (small) at 1280$\times$720; inverse depth fitted to the LiDAR points between 2 and 80\,m with a robust (Cauchy) linear fit \\
Warp & Depth limited to 150\,m; mask eroded by 6\,px \\
Lens detection & HSV saturation above 110 and value above 90; hue below 8 or above 172 (red), 45 to 100 (green); 8 to 4{,}000\,px; above the horizon \\
Lens disc & Radius $2.5\,(1.8\sqrt{A/\pi} + 6) + 10$\,px for a lens of $A$ pixels \\
Output & JPEG, quality 95 \\
\bottomrule
\end{tabularx}
\caption{Settings of the night conversion.}
\label{tab:night-settings}
\end{table}

\paragraph{Negative prompt}
\emph{``The video captures a game playing, with bad crappy graphics and cartoonish frames. It represents a recording of old outdated games. The lighting looks very fake. The textures are very raw and basic. The geometries are very primitive. The images are very pixelated and of poor CG quality. There are many subtitles in the footage. Overall, the video is unrealistic at all. Strong lens flare, glare, bloom and halos around lights, light streaks, oversaturated neon colors, bright daylight sky, overexposed light sources.''}

\begin{figure}[htbp]
  \centering
  \includegraphics[width=\columnwidth]{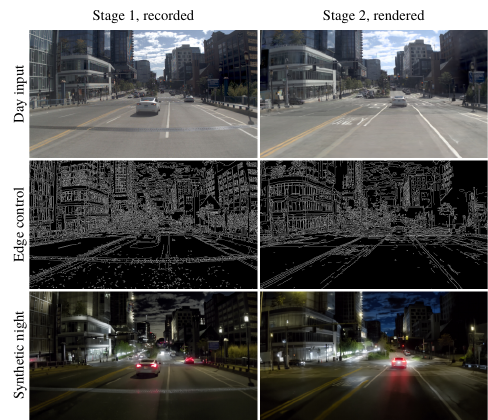}
  \caption{Conversion of the front camera for a navhard scene pair: a recorded stage-1 frame and a rendered stage-2 frame.}
  \label{fig:night-conversion}
\end{figure}

\begin{figure*}[p]
  \centering
  \includegraphics[width=\textwidth]{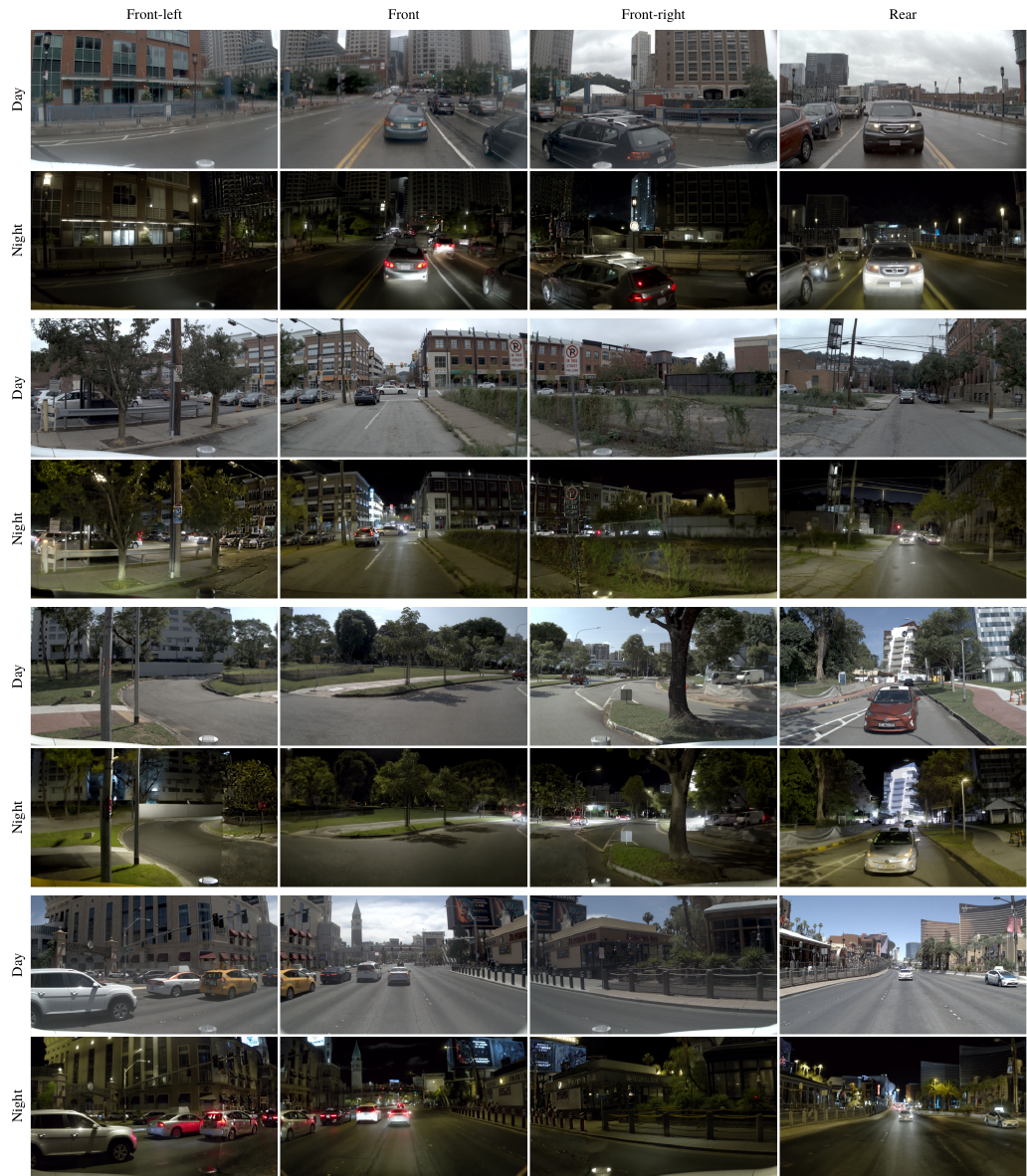}
  \caption{Synthetic night on navtest: four scenes, all converted cameras.}
  \label{fig:night-navtest}
\end{figure*}

\begin{figure*}[p]
  \centering
  \includegraphics[width=\textwidth]{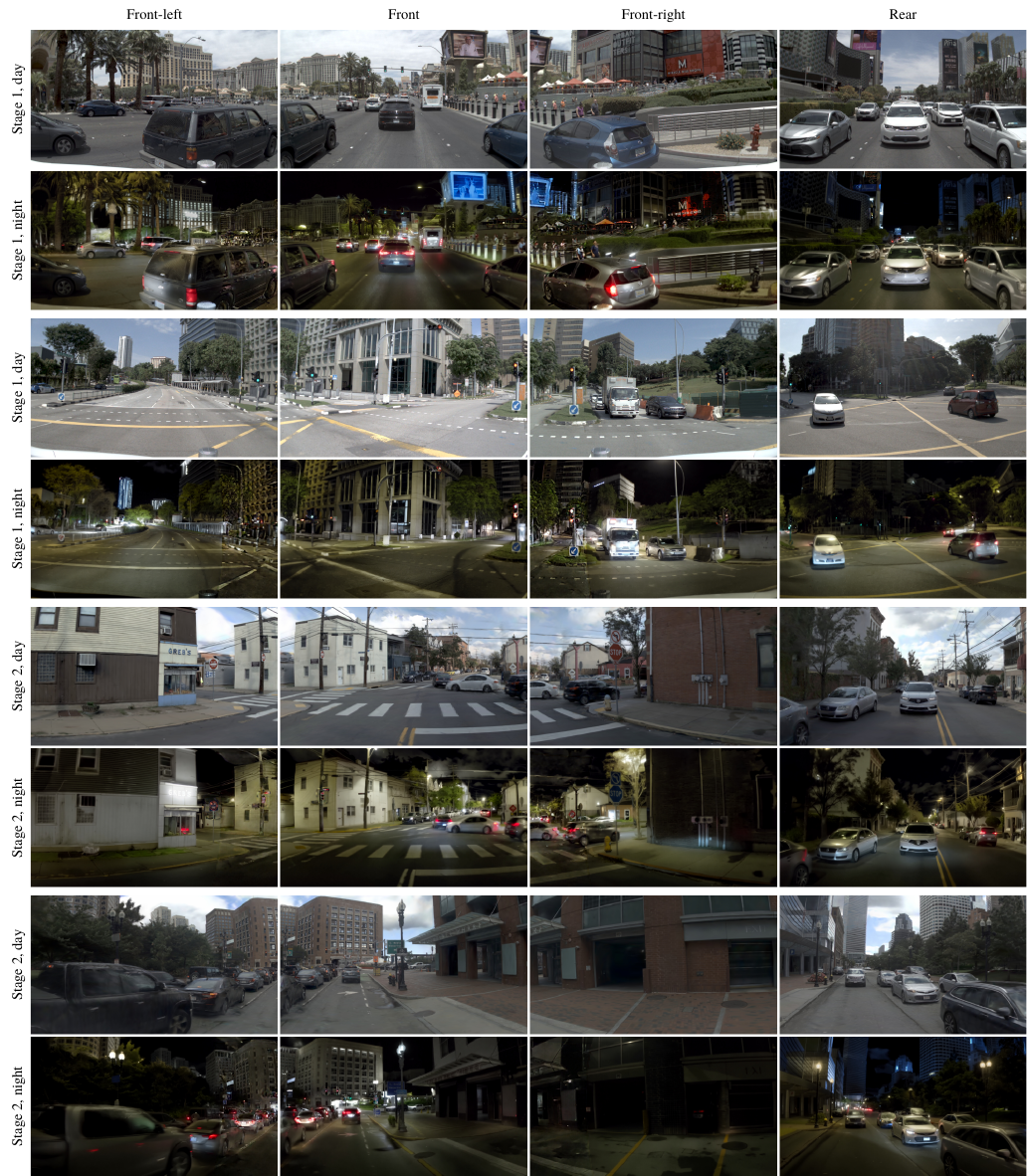}
  \caption{Synthetic night on navhard: recorded stage-1 frames and rendered stage-2 frames, two scenes each.}
  \label{fig:night-navhard}
\end{figure*}

\paragraph{Examples}
\Cref{fig:night-conversion} shows the input, the control map and the result for a stage-1 frame and a stage-2 frame of the same scene pair.
The control map fixes the scene structure for recorded and rendered frames alike.
\Cref{fig:night-navtest,fig:night-navhard} show scenes of the final night sets with the four converted cameras: navtest, and the recorded stage-1 frames and the rendered stage-2 frames of navhard.
The images are shown as the planners read them, without brightening.

\begin{figure*}[!ht]
  \centering
  \includegraphics[width=\textwidth]{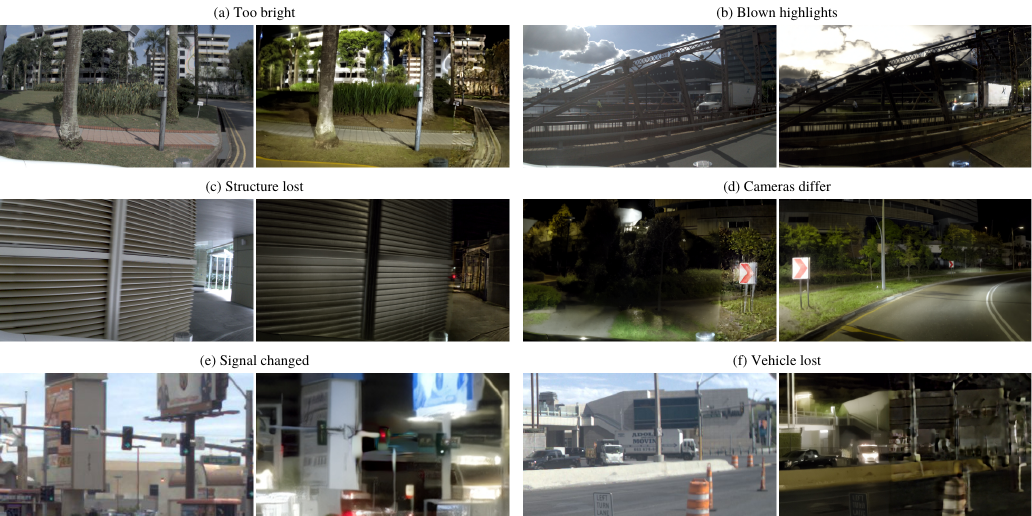}
  \caption{Night images rejected by the gates. (a)--(c), (e), (f): day image and rejected night image; (e) and (f) are crops. (d): front-left and front camera of the rejected night scene.}
  \label{fig:night-rejected}
\end{figure*}

\paragraph{Quality gates}
\Cref{fig:night-rejected} shows examples of images rejected by the gates of \cref{sec:synth-night}.

\paragraph{Second real-night reference}
The FID in \cref{tab:night_validation} is measured against real night images of nuScenes, the dataset of the style reference.
It uses Inception-v3 features of the images resized to 299$\times$299, and the nuScenes reference consists of 3{,}000 images of the three front cameras from the scenes that nuScenes describes as night, without the scene of the style reference.
\Cref{tab:night-fid} repeats it for the same 1{,}845 scenes against a reference that the conversion never reads: 1{,}170 front-camera night images from 39 segments of the Waymo Open Dataset~\cite{sun2020waymo}.
The order is the same for both references: the synthetic night is the closest to real night, followed by the optical control and the day images.

\begin{table}[t]
\centering
\small
\begin{tabular}{@{}lcc@{}}
\toprule
& \multicolumn{2}{c}{\textbf{FID} $\downarrow$ \textbf{to real night}} \\
\cmidrule(l){2-3}
\textbf{Data} & nuScenes~\cite{caesar2020nuscenes} & Waymo~\cite{sun2020waymo} \\
\midrule
Day & 120.8 & 157.0 \\
Optical $-4$ EV & 98.8 & 146.7 \\
Syn.\ night & 87.0 & 110.6 \\
\bottomrule
\end{tabular}
\caption{FID to real night images of two datasets, on navtest. Rows as in \cref{tab:night_validation}.}
\label{tab:night-fid}
\end{table}

\paragraph{Stage 2 of navhard under synthetic night}
\Cref{sec:lidar-help} shows that LiDAR provides a larger nighttime benefit on navhard in stage~1 than in stage~2, where camera-only planners experience smaller performance drops. We attribute this difference to the synthetic camera images used in stage~2. Rendering smooths fine details such as lane markings and object contours, making them less distinct than in recorded images. The night conversion uses the edge map of the daytime image to redraw these details with sharper boundaries, partially restoring the information lost during rendering. As a result, camera-only planners experience smaller day-to-night performance drops in stage~2 than in stage~1, and some even achieve higher scores at night than during the day. \Cref{tab:s2-night} reports the stage-2 daytime and nighttime scores using both the official weights and equal weights over the same scenes.

\begin{table*}[t]
\centering
\small
\begin{tabular}{@{}llccccc@{}}
\toprule
& & \multicolumn{3}{c}{\textbf{Official}} & \multicolumn{2}{c}{\textbf{Equal weight}} \\
\cmidrule(lr){3-5} \cmidrule(l){6-7}
\textbf{Method} & \textbf{Input} & Day, 225 pairs $\uparrow$ & Day, 188 pairs $\uparrow$ & Night, 188 pairs $\uparrow$ & Day $\uparrow$ & Night $\uparrow$ \\
\midrule
LTF~\cite{chitta2022transfuser} & C & 36.9 & 36.8 & 40.4 & 43.5 & 43.2 \\
TransFuser~\cite{chitta2022transfuser} & C+L & 36.4 & 36.3 & 40.9 & 43.0 & 43.2 \\
DiffusionDrive~\cite{liao2025diffusiondrive} & C & 38.0 & 37.7 & 42.5 & 44.0 & 44.4 \\
DiffusionDrive~\cite{liao2025diffusiondrive} & C+L & 41.4 & 42.2 & 42.5 & 46.0 & 46.6 \\
\midrule
ZTRS~\cite{li2025ztrs} & C & 60.7 & 60.8 & 60.6 & 56.0 & 53.6 \\
GTRS-Dense~\cite{li2025gtrs} & C & 58.8 & 57.4 & 56.2 & 53.3 & 51.4 \\
SparseDriveV2~\cite{sun2026sparsedrivev2} & C & 50.0 & 49.8 & 53.4 & 54.2 & 54.0 \\
DrivoR~\cite{kirby2026drivor} & C & 59.4 & 59.1 & 57.1 & 52.4 & 51.1 \\
DrivoR$^\dagger$~\cite{kirby2026drivor} & C & 64.6 & 64.2 & 62.8 & 59.5 & 55.2 \\
FPD-Drive$^\dagger$~\cite{chen2026fpddrive} & C & 65.1 & 64.7 & 63.1 & 61.1 & 57.3 \\
FuseDrive & C+L & 62.5 & 62.0 & 59.6 & 59.7 & 57.3 \\
\bottomrule
\end{tabular}
\caption{Stage-2 EPDMS of navhard by day and under synthetic night. Official: weights of the two-stage protocol. Equal weight: mean over the same stage-2 scenes of the 188 pairs. $\dagger$: trained with additional SimScale synthetic data.}
\label{tab:s2-night}
\end{table*}

\section{FuseDrive details}
\label{sec:suppl-planner}

\paragraph{Network}
\Cref{tab:fusedrive-arch} lists the parts of FuseDrive (\cref{sec:method}).
The perception network follows DAOcc~\cite{yang2025daocc}: the image features are lifted to BEV and fused with the LiDAR BEV features.
The proposal decoder regresses the trajectories directly from learned queries, without anchors.
The critic scores a trajectory from its poses, from the BEV features along the trajectory and from the agent queries.
FuseDrive has 65.0\,M parameters, of which 56.0\,M are in the perception network.

\begin{table*}[t]
\centering
\small
\begin{tabularx}{\textwidth}{@{}lYr@{}}
\toprule
\textbf{Part} & \textbf{Design} & \textbf{Params (M)} \\
\midrule
Input & Three front cameras; LiDAR sweeps of the current and past frames & -- \\
Image encoder & ResNet-50 with FPN; image features lifted to a BEV voxel grid & 25.7 \\
LiDAR encoder & Voxelization and sparse 3D convolutions & 2.7 \\
Fusion and BEV backbone & Convolutional fusion of the camera and LiDAR BEV features; residual BEV backbone with FPN & 25.8 \\
Perception heads & Occupancy head and CenterPoint detection head & 1.7 \\
\midrule
Scene decoder & Transformer decoder with an ego query and agent queries over the BEV tokens and the status token & 3.7 \\
Proposal decoder & Transformer decoder with 64 learned queries; 8 poses per proposal & 4.3 \\
Critic & Trajectory embedding, BEV features along the trajectory and agent context; six sub-score outputs & 1.0 \\
\bottomrule
\end{tabularx}
\caption{Parts of FuseDrive. Above the rule: perception network; below: planner.}
\label{tab:fusedrive-arch}
\end{table*}

\paragraph{Training}
\Cref{tab:fusedrive-train} lists the settings of the joint training stage.

\paragraph{Trajectory selection}
Scoring-based planners combine their predicted sub-scores with selection weights that are set for each benchmark: DrivoR~\cite{kirby2026drivor}, DriveSuprim~\cite{yao2026drivesuprim}, SparseDriveV2~\cite{sun2026sparsedrivev2} and FPD-Drive~\cite{chen2026fpddrive} all select with different weights on NAVSIM~v1 and NAVSIM~v2.
FuseDrive follows this practice with the weights of DrivoR.
On navtest, the selection score of a proposal is the PDMS formula applied to the sub-scores $p$ predicted by the critic,
\begin{equation}
  s_\text{v1} = p_\text{NC}\, p_\text{DAC}\, \frac{5\,p_\text{TTC} + 5\,p_\text{EP} + 2\,p_\text{C}}{12}.
\end{equation}
On navhard, it uses the selection weights that DrivoR reports for NAVSIM~v2,
\begin{equation}
\begin{split}
  s_\text{v2} = {} & 10 \log p_\text{NC} + 13 \log p_\text{DAC} + 6 \log p_\text{DDC} \\
  & + \log\left(14\,p_\text{TTC} + 15\,p_\text{EP} + 2\,p_\text{C}\right).
\end{split}
\end{equation}

\begin{figure*}[t]
  \centering
  \begin{minipage}[t]{0.48\textwidth}
    \vspace{0pt}
    \centering
    \includegraphics[width=0.65\linewidth]{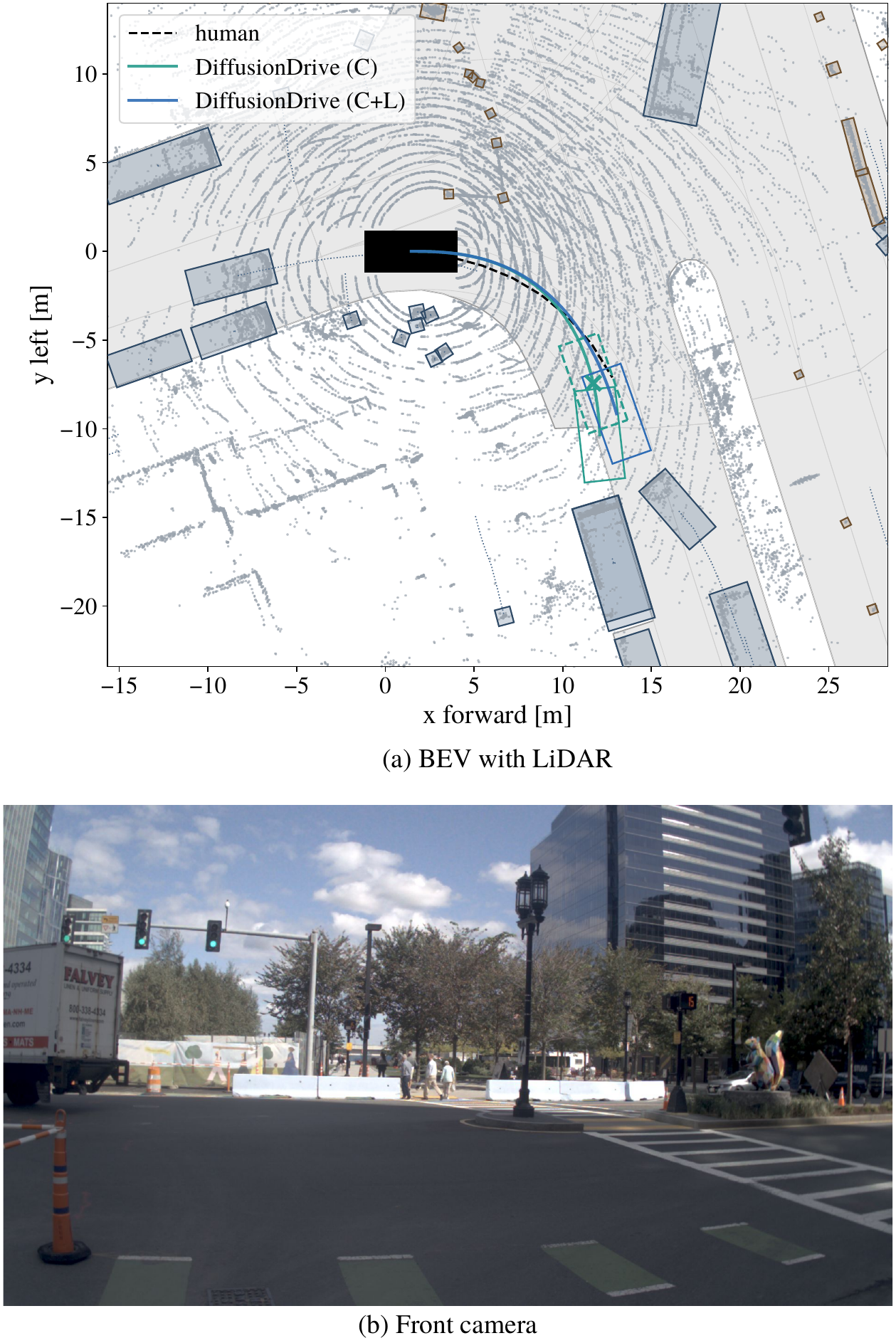}
    \caption{A right turn on navtest. (a) BEV with the recorded LiDAR and the trajectories of DiffusionDrive (C, C+L). (b) Front camera.}
    \label{fig:qualitative}
  \end{minipage}\hfill
  \begin{minipage}[t]{0.48\textwidth}
    \vspace{0pt}
    \centering
    \includegraphics[width=0.65\linewidth]{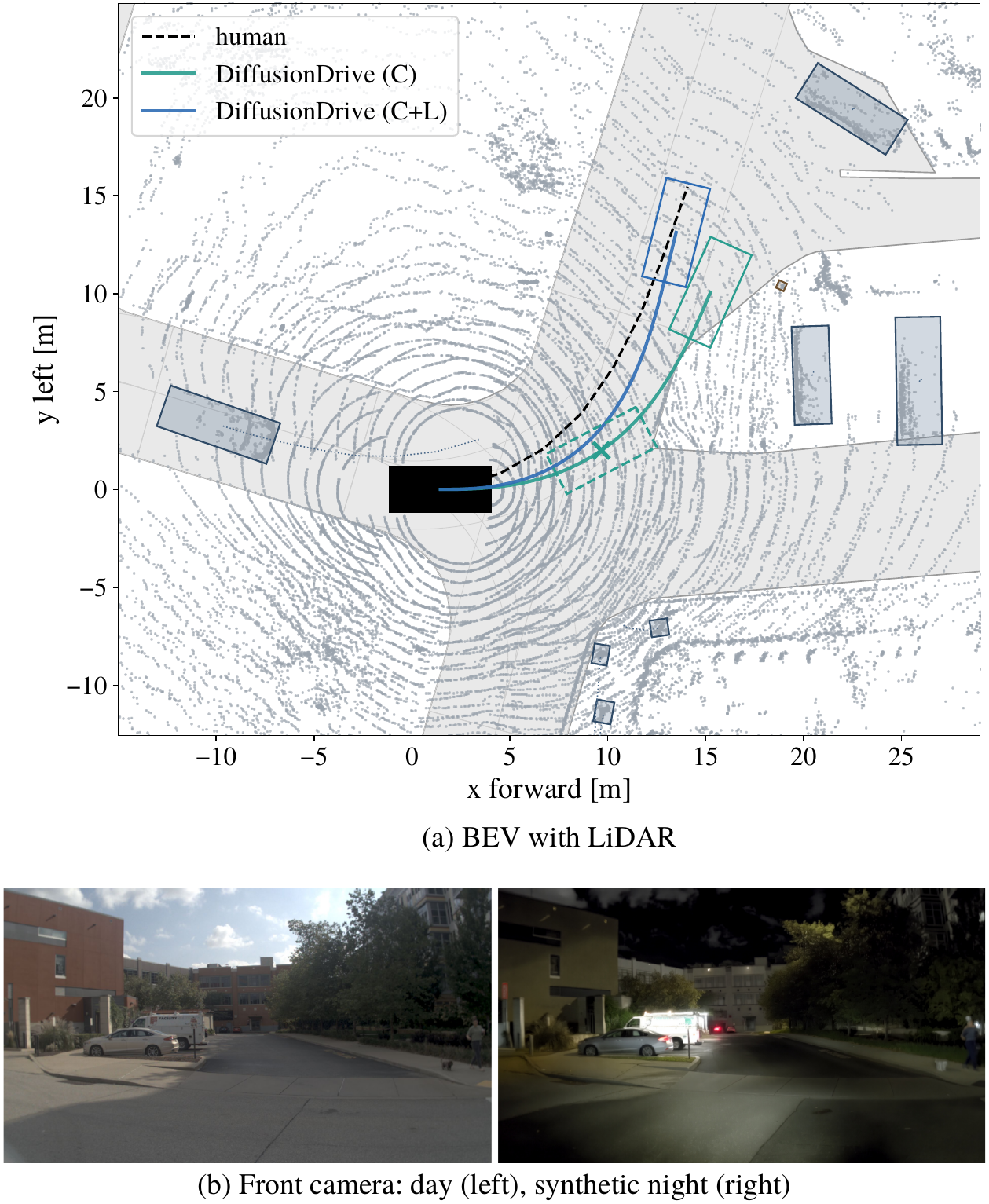}
    \caption{A left turn on navtest under synthetic night. (a) BEV with the recorded LiDAR and the trajectories of DiffusionDrive (C, C+L). (b) Front camera by day and under synthetic night.}
    \label{fig:qualitative-night}
  \end{minipage}
\end{figure*}

\paragraph{Test-time trajectory optimization}
On navhard, the selected proposal is refined with TOAD~\cite{xu2026toad}, which optimizes the trajectory against the critic with the cross-entropy method.
We use the released module with 5 iterations, 64 samples and 8 elites, and keep the optimized trajectory only when the critic scores it higher than the selected proposal.
\Cref{tab:toad} applies the same procedure to two scoring-based baselines, each with its own scorer as the objective.
With TOAD applied to all three planners, FuseDrive has the highest EPDMS (51.2).

\par\medskip\noindent\begin{minipage}{\columnwidth}
\centering
\small
\begin{tabularx}{\columnwidth}{@{}lY@{}}
\toprule
\textbf{Setting} & \textbf{Value} \\
\midrule
Optimizer & AdamW, weight decay 0.01 \\
Learning rate & 2$\times$10$^{-4}$; $\times$0.1 for the perception network, $\times$0.01 for the image backbone \\
Schedule & Cosine, 500 warm-up iterations \\
Batch size & 96 (8 GPUs) \\
Epochs & 30 \\
Gradient clipping & Norm 35 \\
Image augmentation & Random resize, crop, horizontal flip and rotation ($\pm$5.4$^\circ$) \\
\bottomrule
\end{tabularx}
\captionof{table}{Settings of the joint training stage of FuseDrive.}
\label{tab:fusedrive-train}
\end{minipage}\par\medskip

\par\medskip\noindent\begin{minipage}{\columnwidth}
\centering
\small
\begin{tabular}{@{}lccc@{}}
\toprule
\textbf{Method} & S1 $\uparrow$ & S2 $\uparrow$ & EPDMS $\uparrow$ \\
\midrule
ZTRS~\cite{li2025ztrs} & 80.8 & 60.9 & 49.3 \\
DrivoR~\cite{kirby2026drivor} & 81.9 & 58.4 & 48.5 \\
FuseDrive & 82.2 & 62.5 & 51.2 \\
\bottomrule
\end{tabular}
\captionof{table}{Test-time trajectory optimization (TOAD) applied to FuseDrive and two scoring-based baselines on navhard, day. S1 / S2: stage-wise EPDMS.}
\label{tab:toad}
\end{minipage}\par\medskip

\section{Qualitative results}
\label{sec:suppl-qualitative}

\Cref{fig:qualitative} shows a navtest scene with the failure analyzed in \cref{sec:mechanism}: in a turn, the camera-only planner leaves the drivable area and the camera+LiDAR planner stays on the road.
The boxes are the objects of the current frame; dashed boxes and dotted lines are agents that enter later and the recorded tracks.
The outlined footprints are the last pose of each trajectory, and the dashed footprint with the cross is the first pose of the camera-only model outside the drivable area.

\Cref{fig:qualitative-night} shows a navtest scene under synthetic night, drawn in the same way; both trajectories are planned from the night images.
By day, both planners stay on the road in this left turn.
At night, the camera-only planner turns too wide and leaves the drivable area, and the camera+LiDAR planner follows the road.

\end{document}